\documentclass{article}
\usepackage{ijcai27}

\usepackage{times}
\usepackage{soul}
\usepackage{url}
\usepackage[hidelinks]{hyperref}
\usepackage[utf8]{inputenc}
\usepackage[small]{caption}
\usepackage{graphicx}
\usepackage{amsfonts,amsmath,amssymb,amsthm}
\usepackage{booktabs}
\usepackage{algorithm}
\usepackage{algorithmic}
\usepackage{tabularx}
\usepackage[switch]{lineno}

\newtheorem{theorem}{Theorem}

\newtheorem{proposition}{Proposition}
\newtheorem{corollary}{Corollary}

\newtheorem{{definition}}{Definition}

\title{Preference Elicitation through Natural Language Interaction over Multi-Objective Combinatorial Optimization}

\author{
Jayanta Mandi$^1$
\and
Ke Li$^{2}$\and
He Haitao$^1$\\ 
\affiliations
$^1$Loughborough University \and 
$^2$University of Exeter\\
\emails
\{j.mandi1,H.He\}@lboro.ac.uk,
k.li@exeter.ac.uk
}

\begin{document}

\maketitle

\begin{abstract}
Combinatorial optimisation (CO) problems with multiple objectives arise across many domains. Which solution a decision maker (DM) prefers depends on their own preferences. Preference elicitation therefore aims to recommend a personalised solution through interaction with the DM. Large language models (LLMs) let DMs express their feedback in natural language, but they cannot reliably propose feasible plans and cannot prove optimality. We propose PENCIL, an incumbent-challenger framework, that combines the strengths of LLMs with CO solvers. In PENCIL, the LLM interprets the DM's natural language feedback on the incumbent and constructs a new model, and a CO solver solves that model to obtain a new solution, the challenger. If the DM \emph{actually} prefers the challenger, it becomes the new incumbent. The loop continues until the DM is satisfied or the interaction budget is exhausted.
\end{abstract}

\section{Introduction}
Many real-world decisions require finding an optimal solution subject to a predefined set of constraints. Such problems are formulated as combinatorial optimisation (CO) problems \cite{combinatorialbookpapadimitriou}.  They arise in many applications -- conservation planning \cite{BEYER201614,Justeauijcai2019}, vehicle routing \cite{toth2002vehicle,NEURIPS2018VRP}, employee scheduling \cite{CESCHIA2023100379,bleukx_et_alCP.2025.6}, timetabling \cite{DemirovicCP18}, to name a few. CO problems impose integrality requirements on their decision variables \cite{BENGIO2021405}. In a school timetable, for example, a student must be assigned to an integer number of classes, not a fraction. This restriction to discrete integer domains makes CO problems computationally hard in general.
Techniques such as mixed-integer linear programming (MILP) \cite{nemhauser1988integer,floudas2005mixed}, constraint programming (CP) \cite{rossi2006CPBook}, and Boolean satisfiability (SAT) \cite{gomes2008satisfiability} aim to find optimal solutions that respect all required constraints. For large CO problems, heuristic approaches \cite{BlumMetaheuristics} are often used to obtain near-optimal solutions in significantly less time than the exact CO solvers.

Most real-world CO problems contain multiple objectives. For instance, in a routing problem, the decision maker (DM) might want to simultaneously minimise travel time, fuel cost, and makespan \cite{ZAJAC20211}. Traditional multi-objective optimisation \cite{branke2008multiobjective} focuses on finding the set of Pareto-optimal solutions. However, Pareto plots that display one objective against another do not scale beyond a few objectives, and presenting the entire Pareto front leaves the DM to choose from a large set of trade-offs. 

This has motivated a shift towards returning a personalised solution, which reflects the DM's own preferences. Preference elicitation (PE) \cite{dragone2018CPE} is a promising approach, where direct interaction with the DM is possible and affordable. PE approaches present a pair of candidate solutions to the DM, who states which one is preferred. This feedback is then used to propose solutions that might better fit the DM's preferences. Large language models (LLMs) can revolutionise PE because of their ability to provide a more interactive way of eliciting preferences. LLMs let a DM go further than choosing between two plans. A DM can say, in natural language, what they dislike about a plan or what they would like improved. This is important because DMs often struggle to specify upfront how they trade off the objectives against one another. They rather express their priorities more readily once they see a solution and give feedback on what they want to improve. An exam coordinator, for instance, may point out that a proposed schedule is not suitable as it forces too many students into back-to-back exams.

While LLMs let DMs express their feedback in natural language, an LLM should not itself be relied upon to solve the underlying CO problem. Solutions generated directly by an LLM may violate hard constraints, and LLMs do not systematically explore combinatorial search spaces \cite{InCotextOptimization_NEURIPS2024}. In contrast, CO solvers are explicitly designed to efficiently explore the search space respecting the required constraints and eventually returning solutions that are optimal, or near-optimal when a heuristic solver is used.

We therefore propose \emph{Preference Elicitation in Natural-language via Challenger-Incumbent Loop} (PENCIL), a framework that combines the conversational capabilities of LLMs with the optimisation capabilities of CO solvers. PENCIL assigns the two components distinct roles: the LLM interprets the DM's natural-language feedback, while a CO solver -- exact or heuristic, depending on the problem -- searches for a feasible, (near-)optimal solution. In this way, natural-language interaction is used to refine the model, while the optimisation solver remains responsible for obtaining feasible, high-quality solutions.

PENCIL maintains an \emph{incumbent}, initially obtained by solving the original CO model. At each iteration, the DM provides feedback on the incumbent and, where relevant, on previously rejected solutions. PENCIL interprets this feedback and maps it to constraints and modifies the optimisation model. The modified model is then solved to generate a \emph{challenger}: a new feasible solution designed to address the DM's expressed criticism. The DM compares the challenger with the incumbent. If the challenger is preferred, it becomes the new incumbent; otherwise, the incumbent is retained and the rejection provides additional information for subsequent iterations. The process continues until the DM is satisfied or the interaction budget is exhausted.

This solver-in-the-loop framework differs fundamentally from approaches that recommend solutions from a precomputed set of candidate solutions. Unlike MAPLE \cite{mahmud2025maple} and LISTEN \cite{mahmud2025maple}, which recommend solutions from a precomputed candidate pool, PENCIL incorporates the DM’s feedback into the optimisation model and re-solves the CO problem to generate each challenger.
The challenger--incumbent framework provides a second useful property. PENCIL acquires feedback on the solution it proposes. Assuming the DM's preferences are transitive, the final solution is therefore the best among all those that the DM has been shown. This differs from methods that first estimate a preference model from a fixed pool, then optimise it. In a combinatorial space, a small error in the parameter space can change the optimal solution. The final recommendation may then be one the DM never directly compared, and may not even prefer.

To summarize, we make the following contributions:
\begin{itemize}
\item We propose PENCIL, a solver-in-the-loop elicitation framework for multi-objective CO problems. In PENCIL, the LLM acts as an interpreter of natural-language feedback, and based on this interpretation a new model is constructed; a CO solver then solves it. Therefore every solution shown to the DM is feasible and (near-)optimal with respect to the current model.

\item In PENCIL, the DM's criticism of the incumbent, and of previously rejected solutions, is mapped directly to constraints. Re-solving the model this way lets PENCIL generate each challenger to respond directly to the DM's expressed criticism rather than being restricted to a precomputed candidate pool.

\item Each challenger is compared directly against the incumbent before it is shown, so the recommendation is always a solution the DM has explicitly chosen. Assuming transitive preferences, the final incumbent is therefore the DM's most preferred solution among all solutions shown during the elicitation process.

\item We evaluate PENCIL on two CO problems/domains, with an ablation that isolates what natural-language criticism adds over a choice-only baseline. 
\end{itemize}

\section{Related Works}
\paragraph{Preference elicitation for combinatorial optimization.}
Polyhedral methods ~\cite{toubia2004polyhedral,BenabbouL19} are widely used for preference elicitation in multi-objective CO. These methods iteratively shrink a feasible region in the weight space with each query until all remaining weight vectors agree on a solution. However, they typically rely on minimax regret, assume consistent (noise-free) responses, and scale poorly with the number of objectives. Bayesian approaches \cite{bourdache2020} can accommodate noisy responses but are computationally expensive. Constructive Preference Elicitation (CPE) \cite{dragone2018CPE} constructs solutions by solving CO problems during the elicitation process. \citeauthor{defresne2025} \shortcite{defresne2025} extend CPE by selecting queries from a pool of relaxed solutions and fitting a Bradley-Terry model via maximum likelihood, reporting faster and more query-efficient elicitation. \citeauthor{foschini2026preference} \shortcite{foschini2026preference} further extend this approach by incorporating non-domination constraints and upper-confidence-bound-based query diversification. However, these methods rely exclusively on pairwise preference comparisons. We extend this line of research by incorporating natural-language feedback alongside pairwise preference comparisons.
\paragraph{Language models for preference elicitation.}

\citeauthor{austin2024bayesian}~\shortcite{austin2024bayesian} use Bayesian optimisation to determine what information to elicit, while an LLM verbalises the selected queries in natural language. OPEN~\cite{handa2024bayesian} combines Bayesian optimal experimental design with a language model that extracts features and generates information-maximising queries, providing a natural-language interface for preference elicitation. 
LILO~\cite{kobalczyk2026lilo} uses an LLM to translate natural-language feedback into pairwise preference labels for a Gaussian process surrogate. \citeauthor{li2025eliciting}~\shortcite{li2025eliciting} give the LLM a more active role in the elicitation process: it decides which queries to ask and infers the DM's preferences from the resulting dialogue. These approaches operate in settings where candidate queries can be generated directly, such as in a continuous numeric search space. Hence these techniques do not readily transfer to combinatorial optimisation problems with hard constraints.

For combinatorial problems, LAPPI~\cite{LAPPI26} gives LLMs full control to formulate the  optimisation model and setting the parameters with it.
Relying on LLM reasoning for model construction is unstable and token-hungry. In our framework, the model is instead updated by translating the DM's semantic feedback into constraints, which is more reliable and systematic. MAPLE~\cite{mahmud2025maple} is a Bayesian preference elicitation framework. MAPLE selects queries that are most informative based on posterior distributions over preference functions on both natural-language feedback and pairwise rankings. LISTEN~\cite{jovine2026listen} assumes that the DM's preferences are provided upfront as a natural-language description and uses the LLM either to iteratively refine a linear utility function or to compare batches of candidate solutions until a preferred option is identified. These approaches do not integrate preference elicitation directly with a constraint solver, as they recommend solutions from a precomputed candidate pool. In contrast, we integrate natural language feedback for preference elicitation directly into the optimisation process. In PENCIL, the stated choices and natural-language critiques guide the model update and  a new solution is generated which will always satisfy all the hard constraints.

\section{A Language-Guided PE Framework}
\label{sec:pencil_framework}
\subsection{Motivation}
Many real-world CO problems involve multiple, conflicting objectives. In the design of protected area networks \cite{landconservationbillionnet}, for example, a DM may seek to protect species and populations while limiting expenditure and maintaining a compact network since a more compact network can make it easier for species to move between protected areas. Improving one objective may come at the expense of another. Recommending a solution therefore requires understanding how a DM would trade off the different objectives.

A common approach to such multi-objective CO problems is weighted-sum scalarisation \cite{weightedsum2015}. Let $\mathcal{X}$ denote the set of feasible solutions, where each $x \in \mathcal{X}$ satisfies the problem's constraints. Let $g(x)=(g_1(x),\ldots,g_K(x))$ denote the vector of $K$ objective values for a solution $x$. Given a non-negative weight vector, $\lambda=(\lambda_1,\ldots,\lambda_K)$, the weighted-sum scalarisation solves:
\begin{equation}
    \max_{x \in \mathcal{X}} \lambda^\top g(x),
\end{equation}
\noindent where every objective $g_k$ is expressed as a maximisation objective. A minimisation objective can be handled by negating its objective function.

In practice, a DM, may be able to rank objectives by importance, but assigning precise numerical weights to them is very difficult. The primary reason is that, for a finite feasible set, the optimal solution is a piecewise-constant function of the weights. 
Because the feasible set is discrete, changing the weights may have no effect on the recommended solution or may cause it to change abruptly. The following example illustrates this behaviour.

\paragraph{Simplified Example.}
Consider a reserve-design problem with two objectives, the number of species protected ($g_1$) and the budget retained ($g_2$). Suppose the problem has three feasible solutions.
\begin{center}
\begin{tabular}{lcc}
\hline
Solution & Species protected & Budget retained \\
\hline
$x_c$ & 2 & 9 \\
$x_b$ & 5 & 6 \\
$x_a$ & 8 & 2 \\
\hline
\end{tabular}
\end{center}
Let $\alpha \in [0,1]$ be the weight on species protection and $1-\alpha$ the weight on retained budget. The optimal solution is
\[
x^*(\alpha) =
\begin{cases}
x_c & \text{if } 0 \leq \alpha < \tfrac{1}{2},\\
x_b & \text{if } \tfrac{1}{2} < \alpha < \tfrac{4}{7},\\
x_a & \text{if } \tfrac{4}{7} < \alpha \leq 1.
\end{cases}
\]
Increasing $\alpha$ from $0.1$ to $0.4$ leaves the recommended solution unchanged at $x_c$. By contrast, increasing it from $0.49$ to $0.51$ changes the recommendation from $x_c$ to $x_b$, which protects three additional species but retains three fewer budget units. Thus, without a clear understanding of the combinatorial search space, a DM will struggle to determine how to adjust the weights to obtain a desired solution.

Another difficulty is that objectives may be measured in different units and vary over different ranges. Consequently, their influence on the weighted sum depends on both their weights and their scales. Because of these two reasons a DM will find it difficult to provide the numerical weights which will result in the desired solution. It would be easier to express preferences when presented with a concrete solution. For example, after seeing $x_c$, the DM may ask to protect more species. This is the motivation behind designing  a language-guided preference elicitation framework that uses such feedback to generate and compare alternative solutions.

\subsection{Overview of the Framework}
The fundamentals behind the proposed framework is very simple. Our framework maintains an \emph{incumbent} $I$, which is the DM's preferred solution so far, and proposes an alternative, $C$, called a \emph{challenger}. When the DM prefers $C$, it becomes the new incumbent. The framework proceeds iteratively, over a sequence of rounds. If after a iteration, the DM is satisfied with $I$, or names nothing to improve in $I$, the interaction ends. The working principle is explained in Algorithm~\ref{alg:overview}. At each iteration, to construct a challenger, $C$, we pair the incumbent with a \emph{reference} solution $R$ (how $R$ is obtained is explained later) and solve a fusion model. Its solution is $C$. $W_R$ denotes the objectives criticised in $R$.
$W_I$ denotes the objectives of $I$ the DM currently wants improved; 
This f

\paragraph{Persistent bounds.}
A challenger, at iteration $I_t$ must not forget the feedback the DM has already made in earlier iteration $\tau < t$. Therefore, whenever the DM rejects a solution $x$ and criticises its value on objective \(k\), we require every subsequent challenger to improve on that value by at least $\delta_k$. For example, if the DM criticises a solution for saving only 100 species, subsequent challengers must save at least $100+\delta_k$ species.
If a solution $x'$ was criticised on objective $k$ in some round before $t$, every feasible solution $x$ at round $t$ satisfies
\begin{equation}
    g_k(x) \;\ge\; \beta_k^{(t)} \;\ge\; \beta_k(x') \;=\; g_k(x')+\delta_k.
\end{equation}
Note that if the DM later criticises a different solution on the same objective, we essentially update the bound only when the new criticism is more restrictive. In this way, for each objective \(k\), we retain the strictest bound imposed by the feedback so far. These bounds persist for the whole interaction. If the current problem proves infeasible, we ask the DM whether to relax one of the active persistent bounds, and remove whichever ones they agree to.
\begin{algorithm}[t]
\caption{The main interaction loop in PENCIL}
\label{alg:overview}
\begin{algorithmic}[1]
\REQUIRE initial incumbent $I$
\LOOP
    \STATE ask the DM what they would like to improve in $I$
    \IF{DM is satisfied}
        \RETURN $I$
    \ENDIF
    \STATE obtain a reference $R$ from the the rejected archive 
    \STATE $C \gets$ solve the fusion model on $I$ and $R$
    \IF{DM prefers $C$ to $I$}
        \STATE $I \gets C$
    \ENDIF
\ENDLOOP
\end{algorithmic}
\end{algorithm}

\paragraph{Fusion model.}
To compare $I$ against the reference solution, $R$, we partition the set of objectives in three groups: $B$, criticised in both; $O$, criticised in exactly one; and $N$, criticised in neither. We define $b_k:=\max\{g_k(I),g_k(R)\}$ and $w_k:=\min\{g_k(I),g_k(R)\}$. 
For $k\in B$, we add the constraint that the challenger must improve beyond $b_k$ by at least $\delta_k$, since the DM criticised objective $k$ in both $I$ and $R$. This gives: $g_k(x) \ge b_k+\delta_k$ for $k\in B$. 

For $k\in O$, the DM criticises $w_k$ but not $b_k$. For such objectives we introduce a shortfall variable $\rho_k\in[0,1]$ and require objective $k$ in $C$ to be at least as good as the interpolated value $(1-\rho_k)\,b_k+\rho_k\,w_k$. Here $\rho_k$ is a decision variable, whose value is determined by solving the fusion model. $\rho_k=0$ ensures objective $k$ in $C$ is at least as good as $b_k$, the better of $I$ and $R$. $\rho_k=1$, on the other hand, means it is no worse than $w_k$. However, at $\rho_k=1$ the value can still equal $w_k$. Interpolation alone, therefore, does not guarantee the criticised value is actually improved in $C$. So we additionally require $x$ to improve on $w_k$ by at least $\delta_k$. Objectives in $N$ only have persistent bound, only if the DM criticises that objective in an earlier iteration.

Ideally, we want every objective in $O$ to be at least as good as $b_k$, the objetive value not criticised by the DM.  $\rho_k=0$  for every $k\in O$ gives this. As attaining $\rho_k=0$ for every $k\in O$ is not possible in practice, we seek a balanced compromise: we first minimise the largest shortfall, so no single objective is left far behind to let others reach zero. Then we minimise the total shortfall among solutions with the same largest shortfall. This leads to the following lexicographic formulation:
\begin{subequations}
\begin{align}
&\operatorname{lexmin}_{x\in\mathcal X,\,\rho}\quad \left(\max_{k\in O}\rho_k,\ \sum_{k\in O}\rho_k\right)\\
\text{s.t.}\quad
& g_k(x) \ge (1-\rho_k)\,b_k+\rho_k\,w_k, \quad k\in O,\\
& g_k(x) \ge \min\{w_k+\delta_k,\ b_k\}, \quad k\in O,\\
& \rho_k\in[0,1], \quad k\in O,\\
& g_k(x) \ge b_k+\delta_k, \quad k\in B,\\
& g_k(x) \ge \beta_k, \quad \text{active persistent bound.}
\end{align}
\end{subequations}

\subsection{Robustness of the Fusion Objective}
We write $\Delta_k:=b_k-w_k=|g_k(I)-g_k(R)|$, and $g_k^{\max},g_k^{\min}$ for the global extremes of $g_k$ over $\mathcal X$.
Let $K_\rho=\{k\in O:\Delta_k>0\}$. For any $k\in K_\rho$, we define
\begin{equation}
    \rho_k(x)=\frac{[b_k-g_k(x)]_+}{\Delta_k},
\end{equation}
\noindent where $[a]_+=\max\{0,a\}$. 
Consider a utility function restricted to these objectives,
\begin{equation}
     U_\lambda^{K_\rho}(x) =\sum_{k\in K_\rho}\lambda_kg_k(x),
\end{equation}
and the following uncertainty set over preference weights,
\begin{equation}
    \Lambda_{I,R}=
    \left\{
    \lambda\in\mathbb R_+^{|K_\rho|}:
    \sum_{k\in K_\rho}\lambda_k\Delta_k\leq1
    \right\}.
\end{equation}
This set allows every non-negative preference direction over the active objectives, normalised by the differences between the incumbent and the reference.

\begin{proposition}[Robust fusion]
\label{prop:robust-fusion}
For any feasible solution $x$, assuming $K_\rho\neq\emptyset$,
\begin{align*}
    z(x)&:=\max_{k\in K_\rho}\rho_k(x)\\
    &=\max_{\lambda\in\Lambda_{I,R}}
    \Bigl(
    \max\{ U_\lambda^{K_\rho}(I), U_\lambda^{K_\rho}(R)\}
    -  U_\lambda^{K_\rho}(x)
    \Bigr).
\end{align*}
\end{proposition}

\begin{proof}
For any $\lambda\in\Lambda_{I,R}$,
\begin{align*}
    \max\{ U_\lambda^{K_\rho}(I), U_\lambda^{K_\rho}(R)\}-  U_\lambda^{K_\rho}(x)
     \leq
    \sum_{k\in K_\rho}\lambda_k[b_k-g_k(x)]_+\\
     =
    \sum_{k\in K_\rho}\lambda_k\Delta_k\rho_k(x)
    \leq
    z(x)\sum_{k\in K_\rho}\lambda_k\Delta_k
    \leq z(x).
\end{align*}
To establish equality, suppose $z(x)>0$ and let $ k^\prime\in\arg\max_{k\in K_\rho}\rho_k(x)$.
Choosing $\lambda_{k^\prime}=1/\Delta_{k^\prime}$ and $\lambda_k=0$ for all $k\neq k^\prime$ attains this upper bound. If $z(x)=0$, the zero vector attains the bound.
\end{proof}
Proposition~\ref{prop:robust-fusion} shows that minimising the largest relative shortfall is equivalent to minimising a worst-case utility loss. 
For a given weighting $\lambda$, this loss measures how far $x$ is from the better of $I$ and $R$. The worst case is attained by a preference vector that concentrates all its weight on the single objective with the largest relative shortfall.

Let $\mathcal F_{I,R}$ denote the feasible set of the current fusion model and let $C\in\arg\min_{x\in\mathcal F_{I,R}}z(x)$ be an optimal challenger.

\begin{corollary}[Bounding the cost of fusion]
\label{cor:z-bounds-regret}
For any non-negative preference vector $\lambda^\star$ and any subset $A\subseteq K_\rho$,
\begin{align*}
    &\sum_{k\in A}
    \lambda_k^\star\rho_k(C)\Delta_k
    \leq
    \left(\min_{x\in\mathcal F_{I,R}}z(x)\right)
    \sum_{k\in A}\lambda_k^\star\Delta_k.
\end{align*}
\end{corollary}

\begin{proof}
By definition, $\rho_k(C)\leq z(C)$ for every $k\in K_\rho$. Multiplying both sides by $\lambda_k^\star\Delta_k\geq0$ and summing over $A$ gives
\begin{equation}
    \sum_{k\in A}\lambda_k^\star\rho_k(C)\Delta_k
    \leq z(C)\sum_{k\in A}\lambda_k^\star\Delta_k.
\end{equation}
The result follows from the optimality of $C$.
\end{proof}
Corollary~\ref{cor:z-bounds-regret} states that minimising the largest relative shortfall minimises an upper bound on how much utility the challenger may sacrifice on the objectives $K_\rho$.
\subsection{A Regret Bound for the Fusion Model}
\label{sec:regret-bound}
We bound regret with respect to the DM's unknown true preference vector $\lambda^\star\in\mathbb R_+^m$, giving the hidden utility function $U_{\lambda^\star}(x)$. $x^\star$ maximises $U_{\lambda^\star}(x)$. For any feasible solution $x$, regret is $\mathcal R(x)=U_{\lambda^\star}(x^\star)-U_{\lambda^\star}(x)$.
\begin{theorem}[Utility regret of a fusion round]
\label{thm:regret}
Let $C$ be a challenger constructed from $I$ and $R$. Then
\begin{align}
\mathcal R(C)
\leq {}&
\sum_{k\in O\cup B}\lambda_k^\star(g_k^{\max}-b_k)
+ \sum_{k\in O}\lambda_k^\star\rho_k\Delta_k \nonumber \\
&- \sum_{k\in B}\lambda_k^\star\delta_k
+ \sum_{k\in N}\lambda_k^\star(g_k^{\max}-L_k),
\label{eq:fusion-regret}
\end{align}
where $L_k=\max\{g_k^{\min},\beta_k\}$, with $\beta_k$ the active persistent bound on $k$, if any.
\end{theorem}

\begin{proof}
As $g_k(x^\star)\leq g_k^{\max}$ and $\lambda_k^\star\geq 0$,
\begin{equation}
\label{eq_thrm_proof}
    \mathcal R(C) = \sum_{k=1}^{m}\lambda_k^\star\bigl(g_k(x^\star)-g_k(C)\bigr)
    \leq \sum_{k=1}^{m}\lambda_k^\star\bigl(g_k^{\max}-g_k(C)\bigr).
\end{equation}
For $k\in O$, the fusion constraint gives $g_k(C)\geq b_k-\rho_k\Delta_k$, so $g_k^{\max}-g_k(C)\leq (g_k^{\max}-b_k)+\rho_k\Delta_k$. For $k\in B$, the challenger must beat the better of the two solutions by $\delta_k$, so $g_k(C)\geq b_k+\delta_k$ and $g_k^{\max}-g_k(C)\leq(g_k^{\max}-b_k)-\delta_k$. For $k\in N$, feasibility and any active persistent bound give $g_k(C)\geq L_k$, so $g_k^{\max}-g_k(C)\leq g_k^{\max}-L_k$. Summing the three cases gives \eqref{eq:fusion-regret}.
\end{proof}

\subsection{Practical Implementation}
\label{sec:implementation}
Consider the first term of Eq.~\eqref{eq:fusion-regret},
\begin{equation}
\label{eq:first_term}
    \sum_{k\in O\cup B}\lambda_k^\star(g_k^{\max}-b_k),
\end{equation}
This term considers how close the better of $I$ and $R$ comes to each criticised objective's best attainable value. Suppose, for a given objective $k$, the reference $R$ is the best possible solution focused purely on $k$. Then $b_k=g_k^{\max}$, and that objective's contribution in Eq.~\eqref{eq:first_term} becomes zero. Since $\lambda^\star$ is unknown, we cannot know in advance which objective's contribution is the largest. For each objective $k'$, we precompute the lexicographic solution $x^{(k')}$ prioritising $k'$, satisfying $g_{k'}(x^{(k')})=g_{k'}^{\max}$, giving a set $\mathcal L=\{x^{(1)},\ldots,x^{(m)}\}$.
Then the DM can compare these solutions pairwise. If they consistently prefer the higher-utility solution, the resulting incumbent $I_0$ satisfies
\begin{equation}
    \mathcal R(I_0)=\min_{x\in\mathcal L}\mathcal R(x).
\end{equation}

This motivates a two-stage procedure. In our implementation, the implementation as described in Algorithm \ref{alg:overview} is preceded by a warm-starting stage.  
\begin{table*}[h]
	\centering
	\footnotesize
	\setlength{\tabcolsep}{3pt}
	\caption{Land conservation (10 interactions, $5 \times 10^{5}$ method tokens per DM; 50 DMs). Regret: mean $\pm$ standard deviation of the normalised regret over DMs. Tokens and time: the method's own, averaged per DM.}
	\label{tab:results_land}
	\begin{tabularx}{\textwidth}{@{}l*{7}{>{\centering\arraybackslash}X}@{}}
		\toprule
		Metric            & Pool-Choice           & Pool-Choice (Solve Finally) & MAPLE-Language  & \mbox{LISTEN-T}       & \mbox{LISTEN-U}       & \mbox{LLM-Direct}     & PENCIL \\
		\midrule
		Regret            & $0.0419$ $\pm 0.0426$ & $0.0420$ $\pm 0.0452$       & $0.0330$ $\pm 0.0534$  & $0.0837$ $\pm 0.0682$ & $0.1414$ $\pm 0.1930$ & $0.1018$ $\pm 0.0822$ & $\mathbf{0.0184}$ $\mathbf{\pm 0.0273}$ \\
		Tokens ($10^{3}$) & --                    & --                          & $122.2$                & $38.4$                & $18.5$                & $167.5$               & $27.5$ \\
		Time (s)          & $<0.1$                & $2.6$                       & $103.6$                & $9.0$                 & $85.9$                & $334.8$               & $27.1$ \\
		\bottomrule
	\end{tabularx}
\end{table*}

\begin{table*}[h]
	\centering
	\footnotesize
	\setlength{\tabcolsep}{3pt}
	\caption{PC-TSP with 15 nodes (15 interactions, $7.5 \times 10^{5}$ method tokens per DM; 50 DMs). Regret: mean $\pm$ standard deviation of the normalised regret over DMs. Tokens and time: the method's own, averaged per DM.}
	\label{tab:results_pctsp15}
	\begin{tabularx}{\textwidth}{@{}l*{7}{>{\centering\arraybackslash}X}@{}}
		\toprule
		Metric            & Pool-Choice           & Pool-Choice (Solve Finally) & MAPLE-Language  & \mbox{LISTEN-T}       & \mbox{LISTEN-U}       & \mbox{LLM-Direct}     & PENCIL \\
		\midrule
		Regret            & $0.0584$ $\pm 0.0532$ & $0.0540$ $\pm 0.0669$       & $0.0136$ $\pm 0.0205$  & $0.1431$ $\pm 0.1118$ & $0.1663$ $\pm 0.1327$ & $0.0506$ $\pm 0.0355$ & $\mathbf{0.0053}$ $\mathbf{\pm 0.0091}$ \\
		Tokens ($10^{3}$) & --                    & --                          & $248.9$                & $43.5$                & $18.5$                & $198.8$               & $49.3$ \\
		Time (s)          & $<0.1$                & $<0.1$                      & $170.7$                & $27.3$                & $82.9$                & $503.4$               & $35.3$ \\
		\bottomrule
	\end{tabularx}
\end{table*}

\begin{table*}[h]
	\centering
	\footnotesize
	\setlength{\tabcolsep}{3pt}
	\caption{PC-TSP with 20 nodes (15 interactions, $10^{6}$ method tokens per DM; 50 DMs). Regret: mean $\pm$ standard deviation of the normalised regret over DMs. Tokens and time: the method's own, averaged per DM.}
	\label{tab:results_pctsp20}
	\begin{tabularx}{\textwidth}{@{}l*{7}{>{\centering\arraybackslash}X}@{}}
		\toprule
		Metric            & Pool-Choice           & Pool-Choice (Solve Finally) & MAPLE-Language  & \mbox{LISTEN-T}       & \mbox{LISTEN-U}       & \mbox{LLM-Direct}     & PENCIL \\
		\midrule
		Regret            & $0.0341$ $\pm 0.0295$ & $0.0312$ $\pm 0.0344$       & $0.0184$ $\pm 0.0317$  & $0.1224$ $\pm 0.1170$ & $0.1636$ $\pm 0.1268$ & $0.0825$ $\pm 0.0723$ & $\mathbf{0.0074}$ $\mathbf{\pm 0.0088}$ \\
		Tokens ($10^{3}$) & --                    & --                          & $249.0$                & $42.8$                & $18.4$                & $233.3$               & $50.8$ \\
		Time (s)          & $<0.1$                & $0.1$                       & $159.4$                & $25.7$                & $75.2$                & $447.0$               & $39.5$ \\
		\bottomrule
	\end{tabularx}
\end{table*}
\begin{algorithm}[t]
	\caption{The complete two-stage PENCIL framework}
	\label{alg:pencil}
	\begin{algorithmic}[1]
		\REQUIRE objectives $g_1,\ldots,g_m$; initial solution $x^0$; $\mathcal L$; 
		\STATE \textbf{Stage 1: lexicographic warm start}
		\STATE $I \gets x^0$; the DM compares $I$ with the solutions in $\mathcal L$, with \emph{text} feedback,
		and keeps the preferred one
		\STATE rejected archive $\mathcal A \gets \mathcal L \setminus \{I\}$
		\STATE \textbf{Stage 2: refinement with fusion model}
		\LOOP
		\STATE $W_I \gets$ objectives of $I$ the DM wants improved
		\IF{the DM is satisfied or $W_I=\emptyset$}
		\RETURN $I$
		\ENDIF
		\FOR{each target $k' \in W_I$, in the order named}
		\STATE pick $R\in\mathcal A$ not criticised on $k'$, closest to $I$ on $k'$
		\STATE $C \gets$ solve the fusion model on $(I,R)$ 
		\IF{the DM prefers $C$ to $I$}
		\STATE $\mathcal A \gets \mathcal A \cup \{I\}$; $I \gets C$; start a new round
		\ELSE
		\STATE $\mathcal A \gets \mathcal A \cup \{C\}$; record the DM's criticism of $C$; update the persistent bounds $\beta$
		\STATE move on to the next reference, or the next target
		\ENDIF
		\ENDFOR
		\ENDLOOP
	\end{algorithmic}
\end{algorithm}
\paragraph{Stage 1: Lexicographic warm start.}
We call the first stage lexicographic warm-starting. We start from a random initial solution $x^0$, which serves as the initial incumbent $I$. This stage then selects the incumbent $I_0$ using the solutions in $\mathcal L$. 
In this stage, we ask the DM to compare the incumbent with the solutions in $\mathcal L$, and to provide feedback in natural language, keeping the preferred solution each time. We highlight that every one of these solutions in $\mathcal L$ is computed before the interaction began. In this way, after stage 1, we obtain an  $I_0$, which reflects the DM's own preferences, rather than being an arbitrary starting point. Note, however, that $I_0$ is only the best of $x^0$ and these $m$ extreme solutions. Stage 2 iteratively improves it using the fusion model.

We remind that the fusion model requires a reference solution $R$ and the fusion model's shortfall variables are defined exactly for objectives criticised in only one of $I$ and $R$.
A lexicographic solution may perform well on its highest-priority objective at the expense of several others. That is why it can be a good candidate for $R$. Suppose the DM criticises objective $k'$ in the incumbent. The lexicographic solution $x^{(k')}$ was built to maximise $k'$, so it has not itself been criticised there, and it satisfies $g_{k'}(x^{(k')})=g_{k'}^{\max}$. It is therefore a good candidate for being $R$.
Hence, we form a \emph{rejected archive} considering of all the solutions in $\mathcal L$ not selected by the DM during warm-starting. So, stage 1 gives us a personalised incumbent and set of rejected archive without the need to solve any optimization problem.
\paragraph{Stage 2: Refinement with fusion model.}
We start Stage 2 with the incumbent $I_0$ obtained from Stage 1, and proceed in rounds. At each round, the framework asks the DM to identify any objectives in the current incumbent $I$ that they would like improved, or are unhappy with. For one such objective $k'$, the framework searches the rejected archive for a reference solution $R$ that was not criticised on $k'$. Among these, it tries the candidate that improves the least over $I$ on $k'$ first, since a smaller change disturbs the other objectives less in $C$. Once a valid reference is found, the fusion model uses $I$ and $R$ to construct a challenger $C$.

Before presenting $C$ to the DM, the framework checks whether either solution dominates the other. A solution dominates another if it is at least as good on every objective and strictly better on at least one.
If $C$ dominates $I$, it automatically becomes the new incumbent. If $I$ dominates $C$, the challenger is discarded. Otherwise, the DM compares the two solutions, and provides feedback on $C$ in natural language. Their preferred solution becomes the incumbent.

The framework records the objectives the DM criticises in each solution shown, and adds whichever solution the DM does not choose, the incumbent or the challenger, to the same rejected archive introduced in Stage 1. The archive therefore keeps growing throughout the interaction. During the interaction, we stored the feedback to identify which objectives the DM criticises of any solution in the rejected archive. In this way we need not ask the DM for the same feedback again.
If the fusion model is infeasible, we ask the DM whether to relax any active persistent bounds. If the DM agrees, we remove the selected bounds and solve the model again. Otherwise, the round ends and the current incumbent is retained. The interaction stops when the interaction budget is reached, when the DM names no further criticism, or when the fusion model is infeasible and the DM keeps all the bounds.

We call the complete two-stage framework \textbf{Preference Elicitation
in Natural-language via Challenger--Incumbent Loop (PENCIL)}. Algorithm~\ref{alg:pencil} summarises the two stages.

\section{Experimental Evaluation}
\label{sec:experiments}

\subsection{Setup}
We evaluate PENCIL on two combinatorial optimization problems: land conservation and prize-collecting TSP (PC-TSP) at 10, 15 and 20 nodes. 

\subsection{Problems}

\paragraph{Land conservation.}
A decision-maker (DM) selects parcels of land to protect under a fixed budget. Each parcel carries a purchase cost and shelters populations from 15 species, and the four objectives pull in different directions: species saved, budget spent, spatial spread, and protected population \cite{foschini2026anytime}.

\paragraph{Prize-collecting TSP (PC-TSP).}
A production sequencing problem is modelled as a PC-TSP problem \cite{vejar2024efficient}. Here, the nodes represent production jobs, and a tour specifies the order in which jobs are processed. Each job carries a prize for completion and a penalty for being skipped, subject to a minimum total prize collected. The cost of moving between two jobs is the changeover cost reflecting the cost of reconfiguring the machine between consecutive jobs. It consists of four components: width increase, width decrease, thickness increase and thickness decrease. The DM does not know the relative importance of these changeover costs in advance, but can judge what a proposed schedule should improve. Different DMs, reflecting different production processes, may weight these costs differently \cite{defresne2025}.



\paragraph{Simulated DMs}
We simulate 50 DMs for each problem. Each DM has a hidden weight vector over the objectives. The method never sees these weights. The simulated DM compares two solutions and states which one it prefers. A verbaliser turns this choice and any criticism into natural language, so all the methods receive human-style feedback.
\paragraph{Metrics}
We compare the methods on solution quality as well as on token usage and waiting time for the method completion.
\begin{itemize}
	\item \textbf{Normalized Regret:} the normalised utility lost by the final recommendation $\hat{x}$ against the DM's reference solution $x^\star$ using the DM's hidden utility function $U_{\lambda^\star}(.)$:
	\[
	 \frac{1}{ U_{\lambda^\star} (x^\star)} \max\bigl(0,\; U_{\lambda^\star} (x^\star) - U_{\lambda^\star} (\hat{x}) \bigr).
	\]
	
	\item \textbf{Method tokens:} the method's own LLM tokens, including the interpreter, and excluding token used by the verbaliser (the simulated DM).
	\item \textbf{Method time:} the time the DM has to wait for the method to respond. It is the time spent solving, plus the time spent waiting for the method's own LLM calls.
\end{itemize}

\subsection{Compared methods}
We compare PENCIL against the following methods.
\begin{itemize}
\item \textbf{Pool-Choice} learns the objective weights by maximum likelihood from pairwise choices within a fixed pool of solutions \cite{defresne2025}. The final solution is taken from the pool.
\item \textbf{Pool-Choice (Solve Finally)} uses the same learned weights. It then solves the problem once, instead of returning a solution from the pool.
\item \textbf{MAPLE} (MAPLE-Language, $K=5$) is a Bayesian preference elicitation method that uses language \cite{mahmud2025maple}.
\item \textbf{LISTEN} has two variants, LISTEN-T and LISTEN-U \cite{jovine2026listen}.
\item \textbf{LLM-Direct} relies fully on the reasoning of the LLM. It follows a similar incumbent--challenger protocol as PENCIL. The LLM writes every challenger itself, with no solver or other tool. Every proposal call receives the descriptions of problem (its formulation, the objectives with their directions, all instance data and the public model code, to explain the constraints and the metrics), the incumbent $I$ with its objective values, the DM's opening statement, the set $W$ of objectives the DM wants improved and, for each $j\in W$, the solutions that lost a comparison and are better than $I$ on $j$, together with what the DM stated when comparing them. As in PENCIL, the hidden weights and the reference solution are never shown.
\end{itemize}
Within each domain, all methods use the same protocol: the same interaction budget for every interacting method (land conservation 10, PC-TSP 15; LISTEN has no interactions) and the same cap on method tokens per DM for every LLM method (land conservation $5 \times 10^{5}$; PC-TSP $5 \times 10^{5}$, $7.5 \times 10^{5}$ and $10^{6}$ for 10, 15 and 20 nodes). We use \texttt{gpt-5.6-luna} for API calls. Experiments ran on a machine with an Intel Core i7-6700 CPU (3.40\,GHz, 8 threads), 30\,GB RAM. 

\subsection{Results}
\label{sec:results}
All methods use the same protocol: the same interaction budget for every interacting method  and the same cap on method tokens per DM for every LLM method . We report average and standard deviation over 50 simulated DMs for each domain. Method tokens are the method's own LLM tokens, including the interpreter, and never the verbaliser (the simulated DM). Method time is the solver time plus the time spent waiting for the method's own LLM calls. We use \texttt{gpt-5.6-luna} for API calls.
PENCIL has the lowest mean regret in both domains. In land conservation it reaches 0.018, against 0.033 for MAPLE. PENCIL is clearly better than Pool-Choice, both LISTEN variants and LLM-Direct in every domain. Pool-Choice (Solve Finally) improves on Pool-Choice in PC-TSP, but both have higher regret than PENCIL. 

PENCIL also uses fewer tokens than MAPLE and LLM-Direct in every domain. In land conservation it uses 27.5k tokens, against 122.2k for MAPLE and 167.5k for LLM-Direct. Only LISTEN-U uses fewer tokens, and its regret is much higher. PENCIL is also faster than MAPLE and LLM-Direct in land conservation and PC-TSP. The pool-based methods are the fastest, but they have higher regret. 

\section{Conclusion}

Preference elicitation for CO problems has typically learned the DM's weights from pairwise comparisons alone. LLMs now make it possible to go further, because the DM can explain in natural language what they would like to improve. Building on this, we introduced PENCIL, which integrates LLMs into the Constructive Preference Elicitation framework \cite{dragone2018CPE}. PENCIL operates in two stages. The first stage solves lexicographic problems, each favouring a different objective, and the DM compares the solutions to choose an initial incumbent. The second stage refines this incumbent: guided by the DM's criticism, a fusion model combines it with a reference solution to produce a new challenger. 

We evaluated PENCIL on two CO problems: land conservation and PC-TSP. In both, it achieved a lower average regret than the other approaches we compared against. More broadly, these results point to a new paradigm for PE for CO problems. The LLM is used only where language matters, to interpret the DM's feedback and update the model, while the search for a solution is delegated to a CO solver. This division of labour yields not only better solutions but also a judicious use of LLM tokens. 

\paragraph{Future directions.}
PENCIL currently assumes that the base model is specified in advance, and elicitation updates only the parts tied to the DM's preferences. This is reasonable in many applications, where the core model is fixed before deployment and DMs differ mainly in how they balance the objectives. A natural next step is to relax this assumption and generate the model itself, drawing on work on constraint modelling with LLMs using in-context learning \cite{Michailidis_InContextConstraintModelling}.

\bibliographystyle{named}
\bibliography{ijcai27}
\end{document}